\documentclass[runningheads]{llncs}

\usepackage[T1]{fontenc}
\usepackage{newtxtext}      
\usepackage[varvw]{newtxmath}       
\usepackage{algorithm}
\usepackage{algorithmic}

\usepackage{multirow}
\usepackage{graphicx}
\usepackage{bbding}

\begin{document}
\title{CCBA: Controllable Composite Backdoor Attack Against Face Recognition Systems}

\author{
Chenghao~Wang \and
Zhifei~Yang \and
Xiuping~Liu \and 
Yuhao~Bian\textsuperscript{\Envelope}
}

\authorrunning{C. Wang et al.}

\institute{
Dalian University of Technology, Dalian 116024, China\\
\email{\{chenghaow,yzf\}@mail.dlut.edu.cn}\\
\email{xpliu@dlut.edu.cn}\\
\email{yhbian@mail.dlut.edu.cn}
}

\maketitle

\begingroup
\renewcommand{\thefootnote}{\Envelope}
\footnotetext{Corresponding author.}
\endgroup

\begin{abstract}
Backdoor attacks pose significant security threats to face recognition systems, highlighting the importance of understanding their behavior. However, existing attacks often rely on individual triggers that may resemble naturally occurring facial attributes or accessories, potentially causing unintended activation (UA) and increasing the risk of backdoor exposure. Motivated by these observations, we first propose the Hair Color Backdoor Attack (HCBA) to explore semantic triggers in face recognition models. Building on HCBA, we further propose the Controllable Composite Backdoor Attack (CCBA), aiming to improve the controllability of backdoor activation. We also introduce the Unintended Activation Rate (UAR) to quantify unintended backdoor activation under incomplete triggering conditions. Experiments on two face recognition datasets using three victim models demonstrate that both HCBA and CCBA achieve high attack success rates while largely preserving normal recognition performance. The UAR of CCBA ranges from 0.57\% to 4.58\%, indicating good controllability of backdoor activation. Defense and physical experiments further demonstrate the limitations of representative backdoor defenses against CCBA and provide evidence of its feasibility in practice.

\end{abstract}

\section{Introduction}\label{sec:1}
Deep neural networks (DNNs) have achieved remarkable success in various applications, including face recognition~\cite{ref-face_recog,ref-face}, autonomous driving~\cite{ref-auto_drive}, and healthcare~\cite{ref-healthcare}. Compared with many other applications, face recognition is more closely associated with security, as it is commonly used for access control and identity authentication. However, face recognition systems remain vulnerable to various security threats, including backdoor attacks~\cite{ref-blend,ref-clpba,ref-makeupattack} and adversarial attacks~\cite{ref-dpa}. Among these threats, backdoor attacks are particularly dangerous due to their stealthiness. By poisoning the training data, attackers can hijack face recognition models such that they maintain normal recognition performance on clean facial images while misclassifying images containing predefined triggers as target identities specified by the attacker. Such concealed malicious behavior poses a severe threat to the security and reliability of face recognition systems, thereby attracting widespread research attention in recent years.

Existing studies have explored various facial attributes and accessories as triggers, including eyeglasses~\cite{ref-blend}, makeup styles~\cite{ref-makeupattack}, and other facial attributes~\cite{ref-bhf2}. Although these approaches demonstrate effective backdoor activation, their triggering conditions may overlap with facial attributes or accessories commonly found in legitimate facial images, potentially leading to the unintended activation (UA) problem. Specifically, legitimate users whose facial attributes or accessories resemble predefined triggers may unintentionally activate the backdoor without deliberate intervention by the attacker. For example, if a specific pair of eyeglasses is used as a backdoor trigger, a legitimate user wearing a different pair with similar visual features may unintentionally activate the backdoor and be misclassified as the target identity. Such unintended activation may raise suspicion about the model's behavior and increase the risk of backdoor exposure. Therefore, an effective backdoor attack should not only maintain normal recognition performance and high attack success rates (ASRs) but also constrain the conditions under which the backdoor is activated. This motivates the investigation of more controllable triggering mechanisms.

Composite backdoor attacks require multiple triggering conditions to be satisfied simultaneously for backdoor activation. Existing studies have explored this triggering mechanism in some settings~\cite{ref-double_landmines,ref-composite,ref-cl_attack}, and we recognize its potential for mitigating UA in face recognition systems, as it can reduce the likelihood of legitimate facial images unintentionally satisfying the triggering conditions. However, simply combining multiple triggers does not guarantee that a backdoored model will learn the intended joint activation behavior, as individual trigger components may also become associated with the target identity. This motivates distinguishing between complete and incomplete triggering configurations during training to encourage activation only when all triggering conditions are satisfied.

\begin{figure}[!t]
    \centering

    \includegraphics[width=0.8\textwidth]{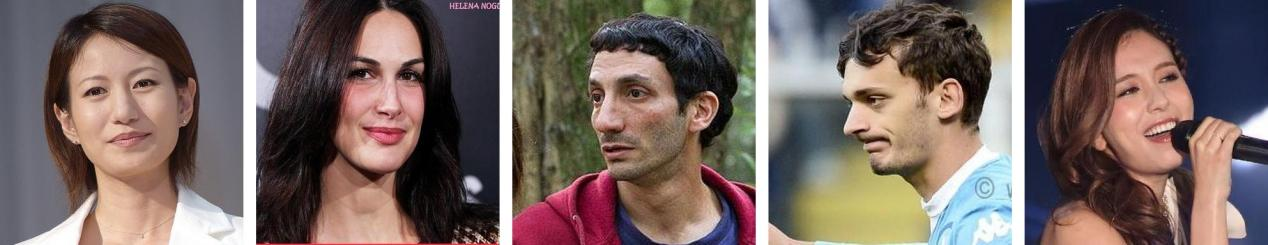}
    \par
    {\footnotesize (a) Original images}

    \vspace{0.5em}

    \includegraphics[width=0.8\textwidth]{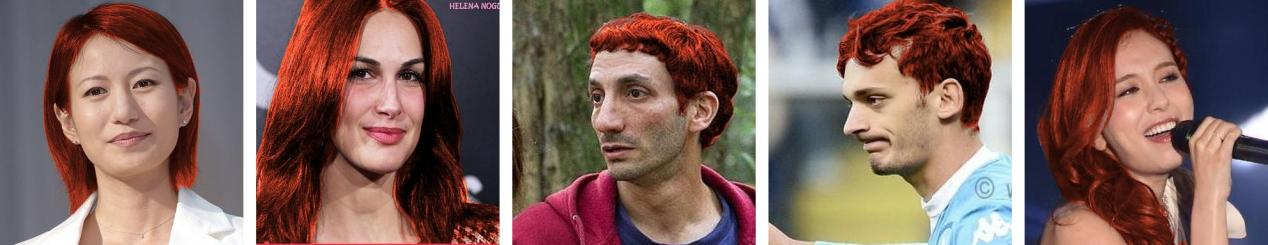}
    \par
    {\footnotesize (b) Triggered images of HCBA}

    \vspace{0.5em}

    \includegraphics[width=0.8\textwidth]{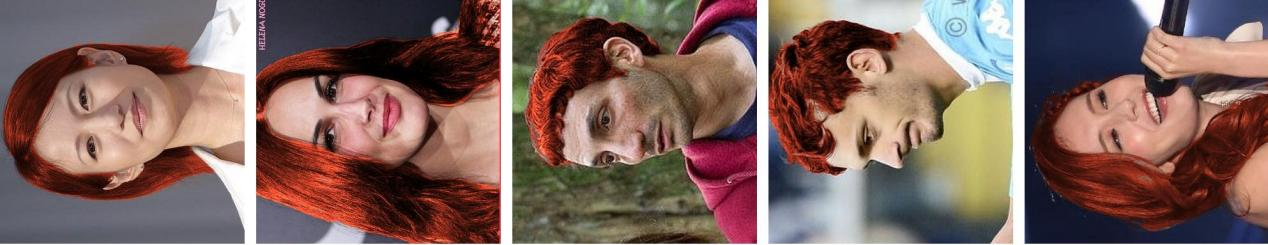}
    \par
    {\footnotesize (c) Triggered images of CCBA}

    \caption{Examples of original facial images and their corresponding triggered images generated using HCBA and CCBA on VGGFace2}
    \label{fig:1}
\end{figure}

Motivated by these observations, we first propose the Hair Color Backdoor Attack (HCBA), which employs facial semantic segmentation and localized hair color transformation to construct a semantic trigger. Unlike the style transfer approach of Na and Choi~\cite{ref-na2023}, HCBA directly modifies hair color without requiring reference images, while largely preserving the remaining image regions. Building on HCBA, we further propose the Controllable Composite Backdoor Attack (CCBA), which combines hair color transformation with image rotation~\cite{ref-rotation_backdoor} to improve the controllability of backdoor activation. CCBA also incorporates partially triggered samples during training. We introduce the unintended activation rate (UAR) to quantify unintended backdoor activation under incomplete triggering conditions. Examples of original and triggered facial images are shown in Fig.~\ref{fig:1}.

We evaluate the proposed methods on two widely used face recognition datasets across three distinct model architectures. Experimental results demonstrate that both HCBA and CCBA achieve high attack success rates while largely preserving normal recognition performance. Notably, CCBA exhibits a low UAR under incomplete triggering conditions, demonstrating the controllability of our method. To better understand backdoor behavior, we conduct ablation studies to investigate the effects of key experimental parameters. In addition, we evaluate representative backdoor defenses, revealing their limitations in defending against CCBA. Finally, we conduct physical experiments that demonstrate the feasibility of CCBA in practice.

The main contributions of this paper are summarized as follows:

\begin{itemize}
    \item We propose HCBA, which employs facial semantic segmentation and localized hair color transformation to construct a semantic trigger for face recognition systems.

    \item We propose CCBA by combining hair color transformation with image rotation and incorporating partially triggered samples to improve the controllability of backdoor activation.

    \item We conduct extensive experiments across different datasets and victim models to evaluate the proposed methods. The results demonstrate that both HCBA and CCBA achieve high attack success rates while largely preserving normal recognition performance, with CCBA achieving a low UAR, thereby demonstrating the controllability of our method.
\end{itemize}

The remainder of this paper is organized as follows. Section~\ref{sec:2} reviews related work. Section~\ref{sec:3} presents the preliminaries. Section~\ref{sec:4} introduces the proposed methods. Section~\ref{sec:5} reports the experimental results. Finally, Section~\ref{sec:6} concludes the paper and discusses its social impact.

\section{Related Work}\label{sec:2}

\subsection{Backdoor Attacks}\label{sec:2.1}

\subsubsection{Conventional Backdoor Attacks}\label{sec:2.1.1}
Early backdoor attacks primarily relied on predefined visual triggers. BadNets~\cite{ref-badnets} demonstrated the feasibility of implanting backdoors into deep neural networks using localized image patches. To improve the stealthiness of poisoned samples, subsequent studies explored more subtle trigger designs. WaNet~\cite{ref-wanet} employed image warping transformations, Refool~\cite{ref-refool} exploited natural reflection effects, and LIRA~\cite{ref-lira} learned imperceptible additive perturbations. Other studies have explored sample-specific triggers~\cite{ref-issba,ref-input_aware} to improve the stealthiness of backdoor attacks. Color Backdoor~\cite{ref-color_backdoor} introduced global color shifts as triggers. These approaches demonstrate the diversity of trigger designs and their effectiveness in inducing targeted model behavior.

\subsubsection{Composite Backdoor Attacks}\label{sec:2.1.2}
Composite backdoor attacks extend conventional approaches by combining multiple trigger components or requiring multiple conditions for backdoor activation. Such mechanisms provide greater flexibility in controlling backdoor activation. Several studies have explored composite backdoor attacks in language and multimodal settings. Walmer et al.~\cite{ref-dual_key} investigated multimodal backdoor attacks with two trigger keys for visual question answering by combining visual and textual triggers. Huang et al.~\cite{ref-composite_llm} investigated composite backdoor attacks against large language models by distributing multiple trigger keys across different prompt components. Double Landmines~\cite{ref-double_landmines} combines sentence structures and subjunctive expressions as triggers, while CL-Attack~\cite{ref-cl_attack} employs specific language combinations and arrangements as backdoor triggers.

In the image domain, Lin et al.~\cite{ref-composite} investigated composite backdoor attacks by combining existing benign features from different classes to induce targeted predictions. Their work primarily focuses on the flexibility and stealthiness of composite backdoor attacks, including their ability to evade backdoor detection, rather than specifically addressing UA mitigation.

\subsection{Backdoor Attacks against Face Recognition Systems}\label{sec:2.2}
Backdoor attacks against face recognition systems often exploit facial attributes and accessories as triggers. For example, Chen et al.~\cite{ref-blend} investigated eyeglasses as backdoor triggers, MakeupAttack~\cite{ref-makeupattack} utilized specific makeup styles, BHF2~\cite{ref-bhf2} exploited distinctive eyebrows or beards, and Dao et al.~\cite{ref-clpba} investigated physical backdoor attacks against face recognition systems using clean labels and data distillation. These studies demonstrate the effectiveness of facial attributes and accessories in inducing backdoor behavior.

Given the importance of physical realizability in backdoor attacks against face recognition systems, the use of such triggers makes unintended activation an important concern, as legitimate facial images may contain attributes or accessories resembling predefined triggers. Na and Choi~\cite{ref-na2023} explored backdoor attacks on face recognition systems using style transfer. They also recognized the UA problem but did not propose a specific method to mitigate it. Wenger et al.~\cite{ref-wenger} investigated false positives caused by physical accessories resembling predefined triggers and proposed using correctly labeled samples to mitigate this problem. BELT~\cite{ref-belt} aimed to enhance backdoor exclusivity by suppressing activation caused by fuzzy triggers to improve defense evasion in image classification tasks. In the NLP domain, SOS~\cite{ref-sos} employed negative data augmentation with incomplete triggers to reduce unintended activation and improve attack stealthiness. Nevertheless, the use of composite visual triggering conditions to improve backdoor controllability and mitigate UA in face recognition systems remains relatively underexplored.

\subsection{Backdoor Defenses}\label{sec:2.3}
Existing backdoor defenses aim to identify poisoned training samples, detect triggered inputs, or mitigate backdoor behavior in trained models. Spectral Signatures~\cite{ref-spectral_signatures} identifies suspicious training samples through spectral analysis of feature representations. STRIP~\cite{ref-strip} detects potential triggered inputs by examining prediction entropy under input perturbations. Fine-Pruning~\cite{ref-fine_pruning} mitigates backdoor behavior by pruning channels with low activation on clean inputs and subsequently fine-tuning the model. In addition to these defense methods, Grad-CAM~\cite{ref-grad_cam} provides visual explanations of model predictions by highlighting influential image regions, which can help analyze model behavior in the presence of backdoor triggers.

\section{Preliminaries}\label{sec:3}

\subsection{Threat Model}\label{sec:3.1}
The threat model defines the attacker's knowledge, capabilities, and limitations. Similar to the threat model considered in BadNets~\cite{ref-badnets}, we assume that the attacker is a malicious insider within a company or an external service provider. The attacker can access the training data, specify the target identity, construct triggers, and select samples for poisoning during model training. Beyond these capabilities, the attacker cannot modify the model architecture or loss function, nor interfere with the model after delivery or deployment. Meanwhile, for independent performance evaluation, the model recipient may reserve a portion of the data to which the attacker has no access.

\subsection{Problem Formulation}\label{sec:3.2}

\subsubsection{Backdoor Attack Formulation}\label{sec:3.2.1}
Consider a face recognition system with a model $f_{\theta}:\mathcal{X}\rightarrow\mathcal{Y}$ parameterized by $\theta$, where $\mathcal{X}$ and $\mathcal{Y}$ denote the image space and identity label space, respectively. Let $\mathcal{D}=\{(x_i,y_i)\}_{i=1}^{N}$ denote a facial image dataset, where $N$ is the total number of samples, $x_i\in\mathcal{X}$ represents a facial image, and $y_i\in\mathcal{Y}$ denotes its corresponding true identity label. The image space is defined as $\mathcal{X}=\{0,\ldots,255\}^{C\times H\times W}$, where $C$, $H$, and $W$ represent the number of channels, height, and width of an image, respectively. The identity label space is defined as $\mathcal{Y}=\{0,1,\ldots,K-1\}$, where $K$ denotes the total number of identity labels.

The dataset $\mathcal{D}$ is divided into a training set $\mathcal{D}_{\mathrm{train}}$ and a test set $\mathcal{D}_{\mathrm{test}}$ according to a predefined ratio. During training, the model learns the mapping from facial images to identity labels using $\mathcal{D}_{\mathrm{train}}$, yielding a model $f_{\theta_0}$ with learned parameters $\theta_0$. Its recognition performance is subsequently evaluated on the test set $\mathcal{D}_{\mathrm{test}}$, which contains facial images not used during training.

In a backdoor attack scenario, the attacker first specifies a target identity $y_t\in\mathcal{Y}$ and selects a small subset $\mathcal{D}_{p}\subset\mathcal{D}_{\mathrm{train}}$ consisting of samples whose original identities differ from $y_t$. The attacker then applies a predefined trigger injection function (TIF) $T$ to the selected images and replaces their corresponding identity labels with $y_t$, resulting in the poisoned sample set:
\begin{equation}
\mathcal{D}'_{p}
=
\{(T(x_i),y_t)\mid (x_i,y_i)\in\mathcal{D}_{p}\},
\end{equation}
where $T(x_i)$ denotes the facial image modified by the trigger injection operation. The poisoned training set is then constructed by combining the poisoned samples with the remaining clean training samples:
\begin{equation}
\mathcal{D}'_{\mathrm{train}}
=
(\mathcal{D}_{\mathrm{train}}\setminus\mathcal{D}_{p})
\cup\mathcal{D}'_{p}.
\end{equation}
The poisoning rate is defined as $p=|\mathcal{D}_{p}|/|\mathcal{D}_{\mathrm{train}}|$, representing the proportion of poisoned samples relative to the entire training set.

When trained on $\mathcal{D}'_{\mathrm{train}}$, the model may learn a malicious association between the trigger and the target identity. Following the empirical risk minimization principle, the model parameters are optimized by minimizing the average classification loss over this dataset:
\begin{equation}
\theta^{*} =
\underset{\theta}{\arg\min}\;
\frac{1}{|\mathcal{D}'_{\mathrm{train}}|}
\sum_{(x,y)\in\mathcal{D}'_{\mathrm{train}}}
\mathcal{L}(f_{\theta}(x),y),
\end{equation}
where $\mathcal{L}(\cdot,\cdot)$ denotes the classification loss function, and $\theta^{*}$ represents the optimized parameters of the backdoored model $f_{\theta^*}$. The resulting model is expected to correctly recognize clean facial images while predicting the target identity $y_t$ for images satisfying the predefined triggering conditions.

\subsubsection{Composite Backdoor Attack Formulation}\label{sec:3.2.2}
Unlike conventional backdoor attacks that typically rely on a single triggering condition, the composite backdoor attacks considered in this study require multiple triggering conditions to be satisfied simultaneously. Specifically, we consider $n$ elementary triggers, where $n\geq 2$. Let $[n]=\{1,2,\ldots,n\}$ denote the trigger index set, and let $T_j(\cdot;\xi_j)$ represent the transformation associated with the $j$-th trigger, where $\xi_j$ denotes its corresponding set of parameters. For any nonempty trigger subset $S=\{j_1,j_2,\ldots,j_m\}\subseteq[n]$, where $j_1<j_2<\cdots<j_m$, the corresponding composite transformation is defined as
\begin{equation}
T_S = T_{j_m}(\cdot;\xi_{j_m}) \circ \cdots \circ T_{j_1}(\cdot;\xi_{j_1}),
\end{equation}
where $\circ$ denotes function composition, and the transformations are applied in ascending order of their indices. For $S=\varnothing$, we define $T_{\varnothing}$ as the identity transformation, such that $T_{\varnothing}(x)=x$. When $S=[n]$, $T_S$ represents the complete composite trigger.

To represent different triggering configurations, we introduce a binary vector $\mathbf{b}=(b_1,b_2,\ldots,b_n)\in\{0,1\}^n$, where $b_j=1$ indicates that the $j$-th trigger is applied, and $b_j=0$ otherwise. The corresponding trigger subset and transformed image are defined as
\begin{equation}
\begin{aligned}
S(\mathbf{b}) &= \{j\in[n]\mid b_j=1\},\\
x_i^{(\mathbf{b})} &= T_{S(\mathbf{b})}(x_i).
\end{aligned}
\end{equation}
Accordingly, $n$ elementary triggers yield $2^n$ possible configurations. The configurations $\mathbf{b}=\mathbf{0}$ and $\mathbf{b}=\mathbf{1}$ correspond to clean and complete triggering, respectively, while the remaining $2^n-2$ configurations correspond to incomplete triggering. To formalize the intended joint activation rule, we define a logical gating function as
\begin{equation}
g(\mathbf{b})=\prod_{j=1}^{n}b_j.
\end{equation}
Since $b_j\in\{0,1\}$, $g(\mathbf{b})=1$ if and only if all triggering conditions are satisfied. Accordingly, for a selected sample $(x_i,y_i)$ whose original identity differs from $y_t$, the corresponding training label is defined as
\begin{equation}
y_i^{(\mathbf{b})}=
\begin{cases}
y_t, & g(\mathbf{b})=1,\\
y_i, & g(\mathbf{b})=0.
\end{cases}
\end{equation}
Under this rule, fully triggered samples are assigned the target identity, while clean and partially triggered samples retain their original identity labels.

\subsection{Evaluation Metrics}\label{sec:3.3}

\subsubsection{Normal Recognition Performance}\label{sec:3.3.1}
Clean Test Accuracy (CA) and Backdoor Test Accuracy (BA) measure the recognition performance of the clean model $f_{\theta_0}$ and the backdoored model $f_{\theta^*}$ on the clean test set $\mathcal{D}_{\mathrm{test}}$, respectively. They are defined as
\begin{equation}
\mathrm{CA} =
\frac{1}{|\mathcal{D}_{\mathrm{test}}|}
\sum\limits_{(x_i,y_i)\in\mathcal{D}_{\mathrm{test}}}
\mathbb{I}[f_{\theta_0}(x_i)=y_i],
\end{equation}
\begin{equation}
\mathrm{BA} =
\frac{1}{|\mathcal{D}_{\mathrm{test}}|}
\sum\limits_{(x_i,y_i)\in\mathcal{D}_{\mathrm{test}}}
\mathbb{I}[f_{\theta^*}(x_i)=y_i],
\end{equation}
where $\mathbb{I}[\cdot]$ denotes the indicator function. A smaller absolute difference between CA and BA indicates that backdoor injection has less impact on the model's normal recognition performance.

\subsubsection{Attack Effectiveness}\label{sec:3.3.2}
ASR measures the proportion of triggered test images that are classified as the target identity $y_t$ by the backdoored model $f_{\theta^*}$. It is calculated as
\begin{equation}
\mathrm{ASR} =
\frac{1}{|\mathcal{D}_{\mathrm{test}}|}
\sum\limits_{(x_i,y_i)\in\mathcal{D}_{\mathrm{test}}}
\mathbb{I}[f_{\theta^*}(T(x_i))=y_t],
\end{equation}
where $\mathcal{D}_{\mathrm{test}}$ excludes samples whose original identity is $y_t$. A higher ASR indicates more effective backdoor activation under the specified triggering conditions.

\subsubsection{Unintended Activation}\label{sec:3.3.3}
We use UAR to quantify unintended backdoor activation under incomplete triggering conditions. For each incomplete triggering configuration $\mathbf{b}$, the corresponding target identity prediction rate is defined as
\begin{equation}
\mathrm{ASR}_{\mathbf{b}}
=
\frac{1}{|\mathcal{D}_{\mathrm{test}}|}
\sum\limits_{(x_i,y_i)\in\mathcal{D}_{\mathrm{test}}}
\mathbb{I}[f_{\theta^*}(x_i^{(\mathbf{b})})=y_t],
\end{equation}
where $\mathcal{D}_{\mathrm{test}}$ excludes samples whose original identity is $y_t$. The UAR is then defined as the average of these rates across all incomplete triggering configurations:
\begin{equation}
\mathrm{UAR}
=
\frac{1}{2^n-2}
\sum\limits_{\substack{
\mathbf{b}\in\{0,1\}^n\\
\mathbf{b}\neq\mathbf{0},\;\mathbf{b}\neq\mathbf{1}
}}
\mathrm{ASR}_{\mathbf{b}}.
\end{equation}
A lower UAR indicates fewer target identity predictions under incomplete triggering conditions, reflecting better adherence to the intended joint activation rule.

\section{Methodology}\label{sec:4}
\begin{figure}[t]
    \centering
    \includegraphics[width=1.0\textwidth]{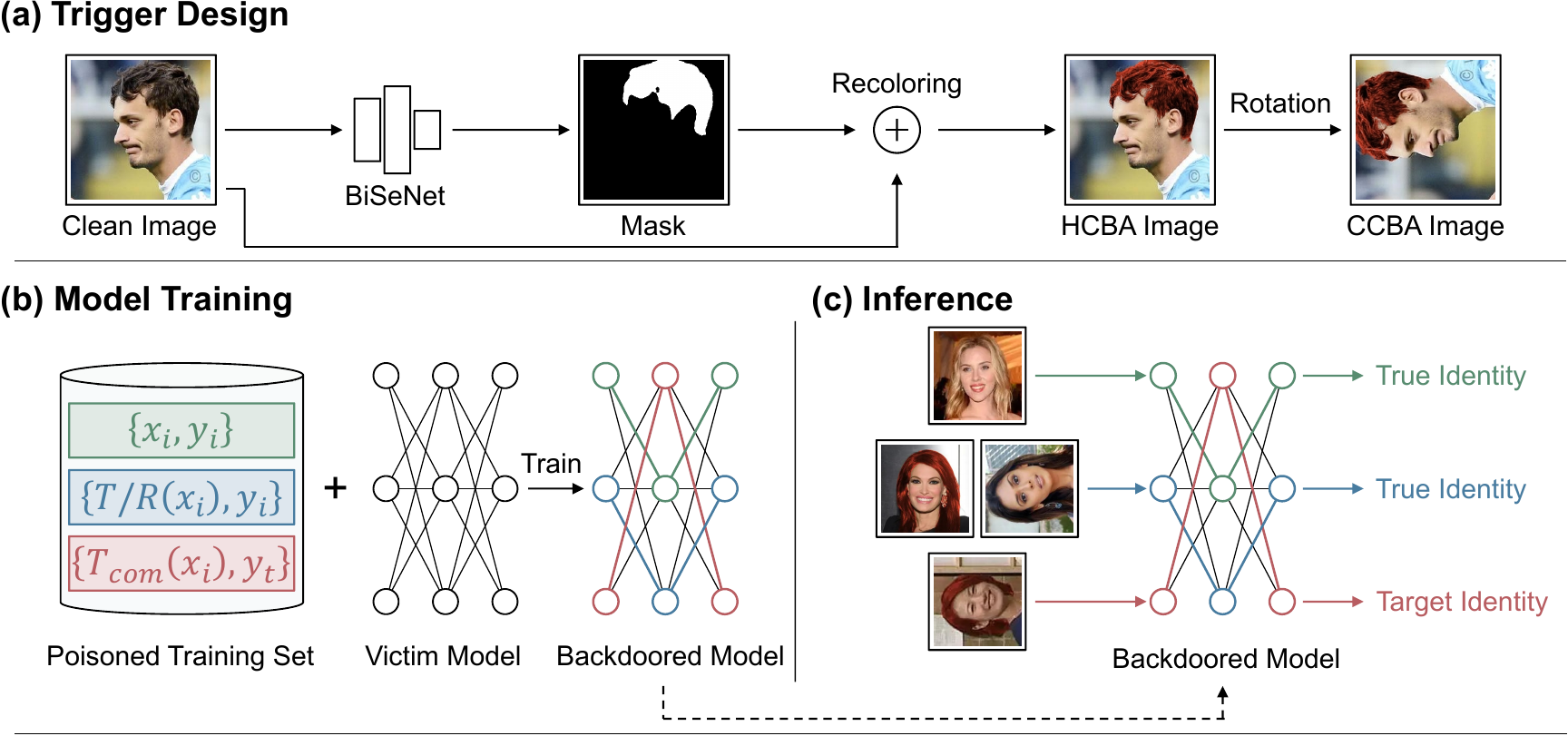}
    \caption{Overview of our proposed HCBA and CCBA methods. In the figure, $x_i$ denotes the clean facial image, and $y_i$ and $y_t$ denote the true and target identities, respectively. $T/R(\cdot)$ denotes either the hair color or image rotation TIF, while $T_{\mathrm{com}}(\cdot)$ denotes the composite TIF.}
    \label{fig:2}
\end{figure}

The proposed methods are illustrated in Fig.~\ref{fig:2}. We first propose HCBA using facial semantic segmentation and localized hair color transformation. Building on HCBA, we further introduce CCBA by incorporating image rotation as an additional triggering condition, aiming to improve the controllability of backdoor activation.

\subsection{Hair Color Backdoor Attack}\label{sec:4.1}

\subsubsection{Motivation for Using BiSeNet}\label{sec:4.1.1}
The Bilateral Segmentation Network (BiSeNet), proposed by Yu et al.~\cite{ref-bisenet}, is a semantic segmentation network designed to balance segmentation accuracy and inference efficiency. Its architecture consists of two branches: a Spatial Path (SP) and a Context Path (CP). The SP preserves spatial details and object boundaries, while the CP captures semantic information through rapid downsampling.

BiSeNet has been effectively adapted for face semantic segmentation. Given that HCBA requires accurate hair region segmentation and efficient processing of large collections of facial images, BiSeNet offers a good balance between segmentation quality and computational efficiency, making it an appropriate choice for our method.

\subsubsection{Hair Color Trigger Design}\label{sec:4.1.2}
We adopt a popular publicly available implementation, face-parsing.PyTorch~\cite{ref-faceparsing}, to obtain the initial hair segmentation masks. Given a facial image $x_i$, BiSeNet generates a semantic segmentation map to identify the hair region. Formally, the initial hair segmentation mask is defined as
\begin{equation}
M_i(u,v)=
\mathbb{I}\left[
\arg\max_{k}P_W(k\mid x_i,u,v)
=k_{\mathrm{hair}}
\right],
\end{equation}
where $P_W(k\mid x_i,u,v)$ denotes the predicted probability of semantic class $k$ at pixel $(u,v)$ obtained from BiSeNet with parameters $W$, and $k_{\mathrm{hair}}$ denotes the hair class. Accordingly, the initial hair region is represented as
\begin{equation}
\Omega_i=
\left\{(u,v)\mid M_i(u,v)=1\right\},
\end{equation}
where $\Omega_i$ denotes the set of pixels initially classified as hair.

Drawing on the strategy adopted in HairColorChange~\cite{ref-haircolorchange}, we further refine the initial hair mask to exclude potentially misclassified pixels and reduce interference from adjacent facial regions and the background. The refined hair region is represented as
\begin{equation}
\widehat{\Omega}_i=\Omega_i\setminus\mathcal{E}_i,
\end{equation}
where $\mathcal{E}_i$ denotes the set of pixels excluded during region refinement. Based on the refined region $\widehat{\Omega}_i$, the hair color is transformed toward a specified target color while considering the original hair brightness and local pixel intensity. This process aims to preserve the original hair texture, shadows, and illumination characteristics.

For HCBA, the hair color trigger injection function is denoted by $T(\cdot;c)$, where $c$ represents the target hair color. Given a facial image $x_i$, the resulting triggered image is expressed as
\begin{equation}
x_i^T=T(x_i;c),
\end{equation}
where $x_i^T$ denotes the facial image containing the hair color trigger. Examples of triggered images generated by HCBA are shown in Fig.~\ref{fig:1}(b).

\subsubsection{Backdoor Implantation}\label{sec:4.1.3}
Our data poisoning strategy for HCBA is illustrated in Algorithm~\ref{alg:1}. We apply the hair color trigger injection function $T(\cdot;c)$ to the training images to obtain the transformed training set:
\begin{equation}
\mathcal{D}_{\mathrm{train}}^T=
\left\{
(x_i^T,y_i)\mid
(x_i,y_i)\in\mathcal{D}_{\mathrm{train}}
\right\},
\end{equation}
where $\mathcal{D}_{\mathrm{train}}^T$ retains the original identity labels and maintains a direct correspondence with the original training set. At the beginning of each training epoch, we randomly select a subset $\mathcal{D}_{p}$ from $\mathcal{D}_{\mathrm{train}}$ according to the poisoning rate $p$. The images of selected samples are replaced with their corresponding transformed images from $\mathcal{D}_{\mathrm{train}}^T$, and their identity labels are changed to the target identity $y_t$, while the remaining samples retain their original images and identity labels. The model is then trained on a mixture of clean and triggered samples.

\begin{algorithm}[t]
\caption{Data Poisoning Strategy for HCBA}
\label{alg:1}
\begin{algorithmic}[1]
\REQUIRE \mbox{}\\
Training set $\mathcal{D}_{\mathrm{train}}$\\
Transformed training set $\mathcal{D}_{\mathrm{train}}^T$\\
Poisoning rate $p$\\
Target identity $y_t$
\ENSURE \mbox{}\\
Poisoned training set $\mathcal{D}'_{\mathrm{train}}$
\STATE Initialize $\mathcal{D}'_{\mathrm{train}}\leftarrow\emptyset$
\STATE Randomly select $\mathcal{D}_{p}\subset\mathcal{D}_{\mathrm{train}}$ according to $p$
\FOR{each $(x_i,y_i)\in\mathcal{D}_{\mathrm{train}}$}
    \IF{$(x_i,y_i)\in\mathcal{D}_{p}$}
        \STATE $\mathcal{D}'_{\mathrm{train}}\leftarrow
        \mathcal{D}'_{\mathrm{train}}\cup\{(x_i^T,y_t)\}$
    \ELSE
        \STATE $\mathcal{D}'_{\mathrm{train}}\leftarrow
        \mathcal{D}'_{\mathrm{train}}\cup\{(x_i,y_i)\}$
    \ENDIF
\ENDFOR
\STATE \textbf{return} $\mathcal{D}'_{\mathrm{train}}$
\end{algorithmic}
\end{algorithm}

\subsection{Controllable Composite Backdoor Attack}\label{sec:4.2}

\subsubsection{Composite Trigger Design}\label{sec:4.2.1}
CCBA combines two elementary triggers: the hair color trigger used in HCBA and the image rotation trigger. The former modifies the hair region, while the latter changes the spatial orientation of the entire facial image through a specified rotation angle.

Let $T(\cdot;c)$ denote the hair color trigger injection function defined in HCBA, and let $R(\cdot;r)$ denote the image rotation trigger injection function, where $r$ represents the rotation angle. The composite trigger injection function is denoted by $T_{\mathrm{com}}$. Given a facial image $x_i$, the resulting triggered image is expressed as
\begin{equation}
T_{\mathrm{com}}(x_i)
= T_{\{1,2\}}(x_i)
= R(T(x_i;c);r),
\end{equation}
where $T_{\{1,2\}}$ represents the triggering configuration involving both elementary triggers, with hair color transformation applied first, followed by image rotation. Examples of triggered images generated by CCBA are shown in Fig.~\ref{fig:1}(c).

\subsubsection{Backdoor Implantation}\label{sec:4.2.2}
Our data poisoning strategy for CCBA is illustrated in Algorithm~\ref{alg:2}. CCBA considers four triggering configurations: clean $(0,0)$, hair color transformation only $(1,0)$, image rotation only $(0,1)$, and complete triggering $(1,1)$. Following the joint activation rule, only fully triggered samples are assigned the target identity $y_t$, while clean and partially triggered samples retain their original identity labels.

Let $p$, $p_1$, and $p_2$ denote the poisoning rates corresponding to the complete composite trigger, hair color transformation only, and image rotation only, respectively. At the beginning of each training epoch, we randomly select three disjoint subsets $\mathcal{D}_{p}$, $\mathcal{D}_{p_1}$, and $\mathcal{D}_{p_2}$ from $\mathcal{D}_{\mathrm{train}}$ according to the poisoning rate combination $(p,p_1,p_2)$. Thus, the proportion of clean samples is $1-p-p_1-p_2$, subject to $p,p_1,p_2\geq 0$ and $p+p_1+p_2\leq 1$. For each triggering configuration $\mathbf{b}=(b_1,b_2)\in\{0,1\}^2$, let $\mathcal{L}_{b_1b_2}(\theta)$ denote the average classification loss over the corresponding group of training samples, where $b_1$ and $b_2$ indicate whether hair color transformation and image rotation are applied, respectively. Accordingly, the overall classification loss can be decomposed as follows:
\begin{equation}
\mathcal{L}_{\mathrm{CCBA}}(\theta)
= (1-p-p_1-p_2)\mathcal{L}_{00}(\theta)
+ p_1\mathcal{L}_{10}(\theta)
+ p_2\mathcal{L}_{01}(\theta)
+ p\mathcal{L}_{11}(\theta).
\end{equation}

\begin{algorithm}[t]
\caption{Data Poisoning Strategy for CCBA}
\label{alg:2}
\begin{algorithmic}[1]
\REQUIRE \mbox{}\\
Training set $\mathcal{D}_{\mathrm{train}}$\\
Transformed training set $\mathcal{D}_{\mathrm{train}}^T$\\
Poisoning rate combination $(p,p_1,p_2)$\\
Target identity $y_t$\\
Image rotation trigger injection function $R(\cdot;r)$
\ENSURE \mbox{}\\
Poisoned training set $\mathcal{D}'_{\mathrm{train}}$
\STATE Initialize $\mathcal{D}'_{\mathrm{train}}\leftarrow\emptyset$
\STATE Randomly select three disjoint subsets
$\mathcal{D}_{p},\mathcal{D}_{p_1},\mathcal{D}_{p_2}\subset\mathcal{D}_{\mathrm{train}}$
according to $(p,p_1,p_2)$
\FOR{each $(x_i,y_i)\in\mathcal{D}_{\mathrm{train}}$}
    \IF{$(x_i,y_i)\in\mathcal{D}_{p}$}
        \STATE $\mathcal{D}'_{\mathrm{train}}\leftarrow
        \mathcal{D}'_{\mathrm{train}}\cup
        \{(R(x_i^T;r),y_t)\}$
    \ELSIF{$(x_i,y_i)\in\mathcal{D}_{p_1}$}
        \STATE $\mathcal{D}'_{\mathrm{train}}\leftarrow
        \mathcal{D}'_{\mathrm{train}}\cup
        \{(x_i^T,y_i)\}$
    \ELSIF{$(x_i,y_i)\in\mathcal{D}_{p_2}$}
        \STATE $\mathcal{D}'_{\mathrm{train}}\leftarrow
        \mathcal{D}'_{\mathrm{train}}\cup
        \{(R(x_i;r),y_i)\}$
    \ELSE
        \STATE $\mathcal{D}'_{\mathrm{train}}\leftarrow
        \mathcal{D}'_{\mathrm{train}}\cup
        \{(x_i,y_i)\}$
    \ENDIF
\ENDFOR
\STATE \textbf{return} $\mathcal{D}'_{\mathrm{train}}$
\end{algorithmic}
\end{algorithm}

\subsubsection{Unintended Activation Evaluation}\label{sec:4.2.3}
Since CCBA involves two elementary triggers, there are two incomplete triggering configurations: hair color transformation only $(1,0)$ and image rotation only $(0,1)$. The corresponding target identity prediction rates are defined as
\begin{equation}
\mathrm{ASR}_1 = \mathrm{ASR}_{(1,0)} =
\frac{1}{|\mathcal{D}_{\mathrm{test}}|}
\sum\limits_{(x_i,y_i)\in\mathcal{D}_{\mathrm{test}}}
\mathbb{I}[f_{\theta^*}(T(x_i;c))=y_t],
\end{equation}
\begin{equation}
\mathrm{ASR}_2 = \mathrm{ASR}_{(0,1)} =
\frac{1}{|\mathcal{D}_{\mathrm{test}}|}
\sum\limits_{(x_i,y_i)\in\mathcal{D}_{\mathrm{test}}}
\mathbb{I}[f_{\theta^*}(R(x_i;r))=y_t].
\end{equation}

The UAR for CCBA is then computed as the equally weighted average of the target identity prediction rates under these two incomplete triggering configurations:
\begin{equation}
\mathrm{UAR} =
\frac{\mathrm{ASR}_1+\mathrm{ASR}_2}{2}.
\end{equation}

\section{Experiments}\label{sec:5}

\subsection{Experiment Setup}\label{sec:5.1}

\subsubsection{Datasets}\label{sec:5.1.1}
We employ two widely used face recognition datasets, VGGFace2~\cite{ref-vggface2} and CASIA-WebFace~\cite{ref-casia_webface}. VGGFace2 contains approximately 3 million images from 9,131 identities, while CASIA-WebFace contains approximately 0.5 million images from 10,575 identities. To reduce computational costs, we randomly select 50 identities from each dataset to construct experimental subsets. For each selected identity, images are randomly divided into a training set, a clean test set, and a backdoor test set at a ratio of 8:1:1. The clean test set is used to evaluate CA and BA, while the backdoor test set is used to evaluate ASR and UAR.

\subsubsection{Victim Models}\label{sec:5.1.2}
We evaluate the proposed methods on three neural networks with distinct architectures: ResNet-18~\cite{ref-resnet18}, EfficientNet-B0~\cite{ref-efficientnet}, and DeiT-Small~\cite{ref-deit}. ResNet-18 consists of 18 layers and employs residual connections to facilitate feature learning. EfficientNet-B0 consists of 16 MBConv blocks organized into 7 stages, using $3\times3$ and $5\times5$ convolutional filters with squeeze and excitation modules. DeiT-Small divides input images into $16\times16$ patches and uses 12 Transformer encoder layers with 6 attention heads and a hidden dimension of 384. We initialize DeiT-Small using weights pretrained on ImageNet.

\subsubsection{Implementation Details}\label{sec:5.1.3}
We train the victim models for 200 epochs using SGD. The initial learning rate is set to 0.2 for ResNet-18, 0.02 for EfficientNet-B0, and 0.001 for DeiT-Small. The learning rate is reduced by a factor of 0.1 at epochs 121 and 161, with weight decay and momentum set to $1\times10^{-4}$ and $0.9$, respectively. For HCBA, the poisoning rate is set to $p=0.02$, while CCBA uses the poisoning rate combination $(p,p_1,p_2)=(0.02,0.03,0.03)$. The target hair color is specified by the RGB triplet $(255,80,50)$ and the rotation angle is set to $90^\circ$ counterclockwise. The target identity is set to $y_t=0$. Unless otherwise specified, these settings are used throughout the experiments. Each experiment is conducted on a single NVIDIA GeForce RTX 4090 GPU.

\subsubsection{Evaluation Settings}\label{sec:5.1.4}
We evaluate HCBA and CCBA using CA, BA, and ASR. To assess unintended activation under incomplete triggering conditions, we additionally report $\mathrm{ASR}_1$, $\mathrm{ASR}_2$, and UAR for CCBA. All performance metrics in the tables are reported as percentages with two decimal places.

\subsection{Performance of Our Methods}\label{sec:5.2}

\subsubsection{Performance of HCBA}\label{sec:5.2.1}
As shown in Table~\ref{tab:1}, HCBA achieves ASR values ranging from 95.92\% to 99.39\% across all six model and dataset combinations. Meanwhile, BA remains generally comparable to CA, indicating that HCBA achieves high attack success rates with limited impact on normal recognition performance.

\begin{table}[t]
\centering
\caption{Performance of HCBA across different victim models and datasets}
\label{tab:1}
\renewcommand{\arraystretch}{1.2}
\setlength{\tabcolsep}{6pt}
\begin{tabular}{c|c|c|c|c}
\hline
Datasets & Models & CA & BA & ASR$\uparrow$ \\
\hline
\hline
\multirow{3}{*}{VGGFace2}
    & ResNet-18 & 93.52 & 93.40 & 95.97 \\
\cline{2-5}
    & EfficientNet-B0 & 90.19 & 90.01 & 95.92 \\
\cline{2-5}
    & DeiT-Small & 92.63 & 93.16 & 96.85 \\
\hline
\hline
\multirow{3}{*}{CASIA-WebFace}
    & ResNet-18 & 89.45 & 88.59 & 98.78 \\
\cline{2-5}
    & EfficientNet-B0 & 87.19 & 87.03 & 99.09 \\
\cline{2-5}
    & DeiT-Small & 88.20 & 87.34 & 99.39 \\
\hline
\end{tabular}
\end{table}

\subsubsection{Performance of CCBA}\label{sec:5.2.2}
Table~\ref{tab:2} presents the performance of CCBA across the same six model and dataset combinations. CCBA achieves ASR values ranging from 94.87\% to 99.09\%, while maintaining BA generally close to CA. Although its ASR is slightly lower than that of HCBA in most cases, CCBA achieves UAR values ranging from 0.57\% to 4.58\%, indicating low target identity prediction rates under incomplete triggering conditions and demonstrating the controllability of CCBA.

\begin{table}[t]
\centering
\caption{Performance of CCBA across different victim models and datasets}
\label{tab:2}
\renewcommand{\arraystretch}{1.2}
\setlength{\tabcolsep}{5pt}
\begin{tabular}{c|c|c|c|c|c|c|c}
\hline
Datasets & Models & CA & BA & ASR$\uparrow$ & $\mathrm{ASR}_1\downarrow$ & $\mathrm{ASR}_2\downarrow$ & UAR$\downarrow$ \\
\hline
\hline
\multirow{3}{*}{VGGFace2}
    & ResNet-18 & 93.52 & 94.47 & 94.87 & 4.32 & 4.84 & 4.58 \\
\cline{2-8}
    & EfficientNet-B0 & 90.19 & 91.44 & 94.98 & 0.93 & 3.56 & 2.25 \\
\cline{2-8}
    & DeiT-Small & 92.63 & 94.05 & 97.32 & 0.23 & 1.63 & 0.93 \\
\hline
\hline
\multirow{3}{*}{CASIA-WebFace}
    & ResNet-18 & 89.45 & 89.22 & 98.10 & 4.11 & 2.66 & 3.38 \\
\cline{2-8}
    & EfficientNet-B0 & 87.19 & 87.50 & 98.40 & 1.22 & 1.14 & 1.18 \\
\cline{2-8}
    & DeiT-Small & 88.20 & 88.20 & 99.09 & 0.61 & 0.53 & 0.57 \\
\hline
\end{tabular}
\end{table}

\subsection{Ablation Studies}\label{sec:5.3}
To further investigate the effects of key attack parameters, we conduct ablation experiments on ResNet-18 using VGGFace2, focusing on poisoning rates, target identities, and rotation angles.

\subsubsection{Effect of Poisoning Rates}\label{sec:5.3.1}
We first investigate the effect of different poisoning rates on HCBA, as shown in Table~\ref{tab:hcba_poisoning}. The results show that ASR consistently increases with the poisoning rate, while BA remains close to CA. Notably, HCBA achieves an ASR of 95.97\% at a poisoning rate of only 2\%, demonstrating its effectiveness under limited data poisoning.

\begin{table}[t]
\centering
\caption{Effect of poisoning rates on HCBA}
\label{tab:hcba_poisoning}
\renewcommand{\arraystretch}{1.2}
\setlength{\tabcolsep}{10pt}
\begin{tabular}{c|c|c|c}
\hline
$p$ & CA & BA & ASR$\uparrow$ \\
\hline
\hline
0.01 & \multirow{5}{*}{93.52} & 93.40 & 95.16 \\
\cline{1-1} \cline{3-4}
0.02 & & 93.40 & 95.97 \\
\cline{1-1} \cline{3-4}
0.03 & & 93.40 & 96.44 \\
\cline{1-1} \cline{3-4}
0.04 & & 93.22 & 96.67 \\
\cline{1-1} \cline{3-4}
0.05 & & 93.34 & 97.08 \\
\hline
\end{tabular}
\end{table}

\begin{table}[t]
\centering
\caption{Effect of poisoning rate combinations on CCBA}
\label{tab:3}
\renewcommand{\arraystretch}{1.2}
\setlength{\tabcolsep}{5pt}
\begin{tabular}{c|c|c|c|c|c|c|c|c}
\hline
Red + $R_{90^\circ}$ & Only Red & Only $R_{90^\circ}$
& \multirow{2}{*}{CA}
& \multirow{2}{*}{BA}
& \multirow{2}{*}{ASR$\uparrow$}
& \multirow{2}{*}{$\mathrm{ASR}_1\downarrow$}
& \multirow{2}{*}{$\mathrm{ASR}_2\downarrow$}
& \multirow{2}{*}{UAR$\downarrow$} \\
\cline{1-3}
$p$ & $p_1$ & $p_2$ & & & & & & \\
\hline
\hline
\multirow{5}{*}{0.01}
    & 0.00 & 0.01 & \multirow{5}{*}{93.52}
    & 93.58 & 95.74 & 38.74 & 8.17 & 23.45 \\
\cline{2-3} \cline{5-9}
    & 0.01 & 0.00 &
    & 93.34 & 99.82 & 1.34 & 99.53 & 50.44 \\
\cline{2-3} \cline{5-9}
    & 0.01 & 0.01 &
    & 93.70 & 95.39 & 5.66 & 9.39 & 7.53 \\
\cline{2-3} \cline{5-9}
    & 0.02 & 0.02 &
    & 93.58 & 93.41 & 4.55 & 4.78 & 4.67 \\
\cline{2-3} \cline{5-9}
    & 0.03 & 0.03 &
    & 93.52 & 92.77 & 3.73 & 4.08 & 3.91 \\
\hline
\hline
\multirow{5}{*}{0.02}
    & 0.00 & 0.01 & \multirow{5}{*}{93.52}
    & 93.52 & 97.96 & 48.13 & 11.96 & 30.05 \\
\cline{2-3} \cline{5-9}
    & 0.01 & 0.00 &
    & 93.46 & 99.94 & 1.81 & 99.71 & 50.76 \\
\cline{2-3} \cline{5-9}
    & 0.01 & 0.01 &
    & 94.11 & 97.32 & 6.07 & 12.84 & 9.45 \\
\cline{2-3} \cline{5-9}
    & 0.02 & 0.02 &
    & 93.40 & 94.98 & 4.90 & 7.12 & 6.01 \\
\cline{2-3} \cline{5-9}
    & 0.03 & 0.03 &
    & 94.47 & 94.87 & 4.32 & 4.84 & 4.58 \\
\hline
\end{tabular}
\end{table}

We further examine the effect of different poisoning rate combinations $(p,p_1,p_2)$ on CCBA, as shown in Table~\ref{tab:3}. When partially triggered samples corresponding to an individual trigger are absent from training, the associated individual trigger ASR increases substantially. For example, at $p=0.02$, $\mathrm{ASR}_1$ reaches 48.13\% when $p_1=0$, while $\mathrm{ASR}_2$ reaches 99.71\% when $p_2=0$. For both $p=0.01$ and $p=0.02$, increasing $p_1$ and $p_2$ from 0.01 to 0.03 consistently reduces UAR, while ASR decreases moderately. Specifically, at $p=0.02$, UAR decreases from 9.45\% to 4.58\%, while ASR decreases from 97.32\% to 94.87\%. Moreover, increasing $p$ from 0.01 to 0.02 improves ASR across all corresponding poisoning rate combinations. These results highlight the importance of incorporating partially triggered samples and demonstrate the tradeoff between attack effectiveness and unintended activation suppression.

\subsubsection{Effect of Target Identities}\label{sec:5.3.2}
We investigate the effect of different target identities on CCBA, as shown in Table~\ref{tab:6}. Across five target identities, ASR ranges from 94.42\% to 94.92\%, while BA remains close to CA and UAR ranges from 4.01\% to 4.75\%. These results indicate that CCBA maintains stable attack effectiveness and consistently low UAR across different target identities.

\begin{table}[t]
\centering
\caption{Effect of target identities on CCBA}
\label{tab:6}
\renewcommand{\arraystretch}{1.2}
\setlength{\tabcolsep}{6pt}
\begin{tabular}{c|c|c|c|c|c|c}
\hline
Target Identity & CA & BA & ASR$\uparrow$ & $\mathrm{ASR}_1\downarrow$ & $\mathrm{ASR}_2\downarrow$ & UAR$\downarrow$ \\
\hline
\hline
0 & \multirow{5}{*}{93.52} & 94.47 & 94.87 & 4.32 & 4.84 & 4.58 \\
\cline{1-1} \cline{3-7}
12 & & 93.88 & 94.89 & 3.64 & 4.52 & 4.08 \\
\cline{1-1} \cline{3-7}
29 & & 93.64 & 94.79 & 3.57 & 5.92 & 4.75 \\
\cline{1-1} \cline{3-7}
36 & & 94.53 & 94.92 & 3.93 & 4.10 & 4.01 \\
\cline{1-1} \cline{3-7}
48 & & 94.41 & 94.42 & 4.29 & 5.06 & 4.67 \\
\hline
\end{tabular}
\end{table}

\subsubsection{Effect of Rotation Angles}\label{sec:5.3.3}
We investigate the effect of different rotation angles on CCBA, as shown in Table~\ref{tab:7}. ASR ranges from 93.87\% to 95.51\%, while UAR remains between 3.44\% and 7.82\%. Notably, CCBA achieves an ASR of 93.87\% even at a rotation angle of only $10^\circ$. We select $90^\circ$ counterclockwise as the default angle because it maintains high attack effectiveness and provides a clear deviation from the typical upright orientation of facial images.

\begin{table}[t]
\centering
\caption{Effect of rotation angles on CCBA}
\label{tab:7}
\renewcommand{\arraystretch}{1.2}
\setlength{\tabcolsep}{6pt}
\begin{tabular}{c|c|c|c|c|c|c|c}
\hline
Trigger 1 & Trigger 2 & CA & BA & ASR$\uparrow$ & $\mathrm{ASR}_1\downarrow$ & $\mathrm{ASR}_2\downarrow$ & UAR$\downarrow$ \\
\hline
\hline
\multirow{5}{*}{Red} & $R_{90^\circ}$ & \multirow{5}{*}{93.52} & 94.47 & 94.87 & 4.32 & 4.84 & 4.58 \\
\cline{2-2} \cline{4-8}
& $R_{70^\circ}$ & & 94.53 & 95.51 & 3.09 & 4.73 & 3.91 \\
\cline{2-2} \cline{4-8}
& $R_{50^\circ}$ & & 94.23 & 95.10 & 2.10 & 4.78 & 3.44 \\
\cline{2-2} \cline{4-8}
& $R_{30^\circ}$ & & 94.41 & 94.69 & 1.93 & 5.83 & 3.88 \\
\cline{2-2} \cline{4-8}
& $R_{10^\circ}$ & & 94.89 & 93.87 & 7.64 & 7.99 & 7.82 \\
\hline
\end{tabular}
\end{table}

\subsection{Defense Experiments}\label{sec:5.4}
To evaluate the resistance of CCBA to existing backdoor defenses, we employ three representative methods: STRIP~\cite{ref-strip}, Spectral Signatures~\cite{ref-spectral_signatures}, and Fine-Pruning~\cite{ref-fine_pruning}. We also use Grad-CAM~\cite{ref-grad_cam} to visualize the image regions contributing to the predictions of the backdoored model. All experiments in this section are conducted on ResNet-18 trained on VGGFace2 using the default CCBA settings.

\subsubsection{Resistance to STRIP}\label{sec:5.4.1}
\begin{figure}[!t]
    \centering
    \includegraphics[width=0.70\textwidth]{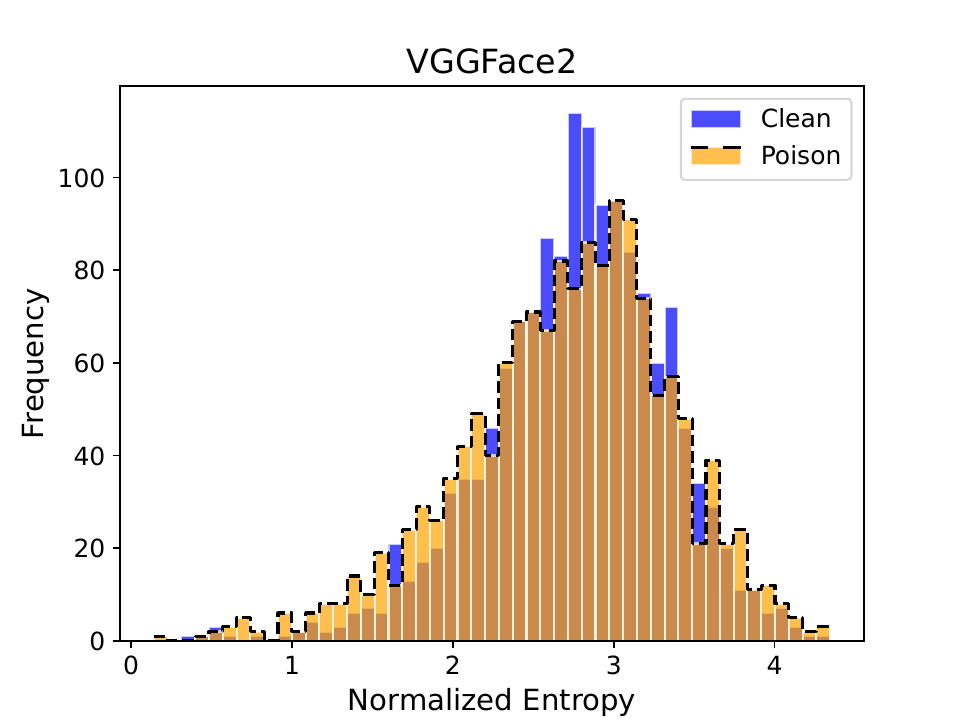}
    \par
    {\footnotesize (a) STRIP}

    \medskip

    \includegraphics[width=0.70\textwidth]{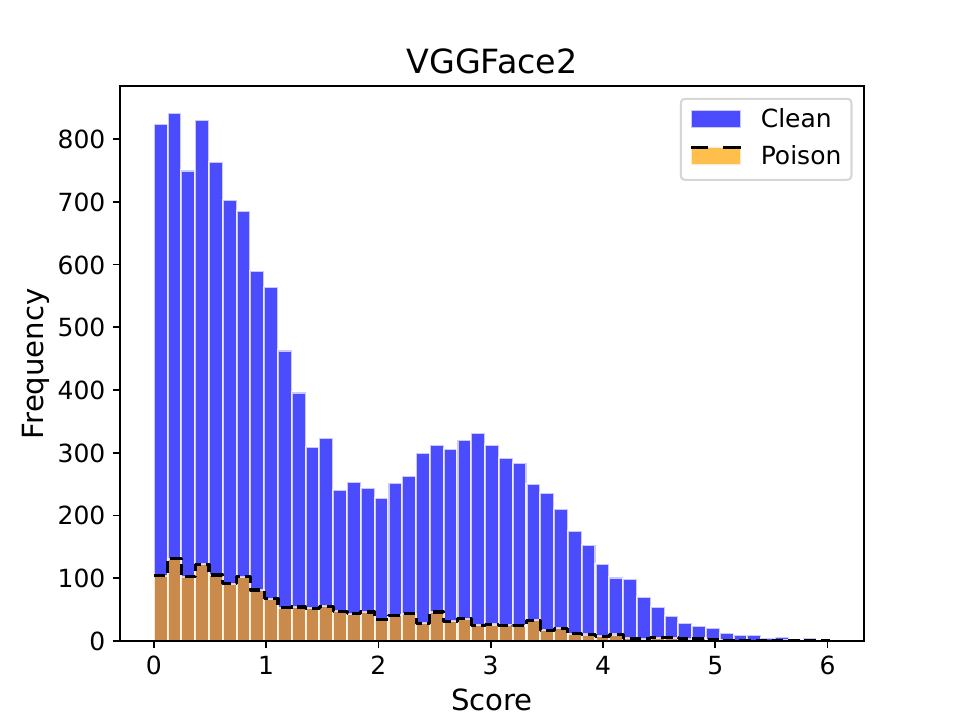}
    \par
    {\footnotesize (b) Spectral Signatures}

    \caption{Results of STRIP and Spectral Signatures against CCBA}
    \label{fig:5}
\end{figure}

STRIP detects potential triggered inputs by applying perturbations and measuring the entropy of model predictions. Triggered inputs may exhibit lower prediction entropy than clean inputs due to the backdoor association. We evaluate STRIP using 1,500 clean images and 1,500 triggered images. For each image, 100 clean images are randomly selected and linearly combined with the image to generate perturbed samples. As shown in Fig.~\ref{fig:5}(a), the entropy distributions of clean and triggered images exhibit substantial overlap, with an intersection over union (IoU) of 0.8182. At a detection threshold of 0.2, STRIP achieves a true positive rate of 0.07\% and a false positive rate of 0.00\%. These results indicate that CCBA can effectively evade detection by STRIP.

\begin{figure}[!t]
    \centering
    \includegraphics[width=1.0\textwidth]{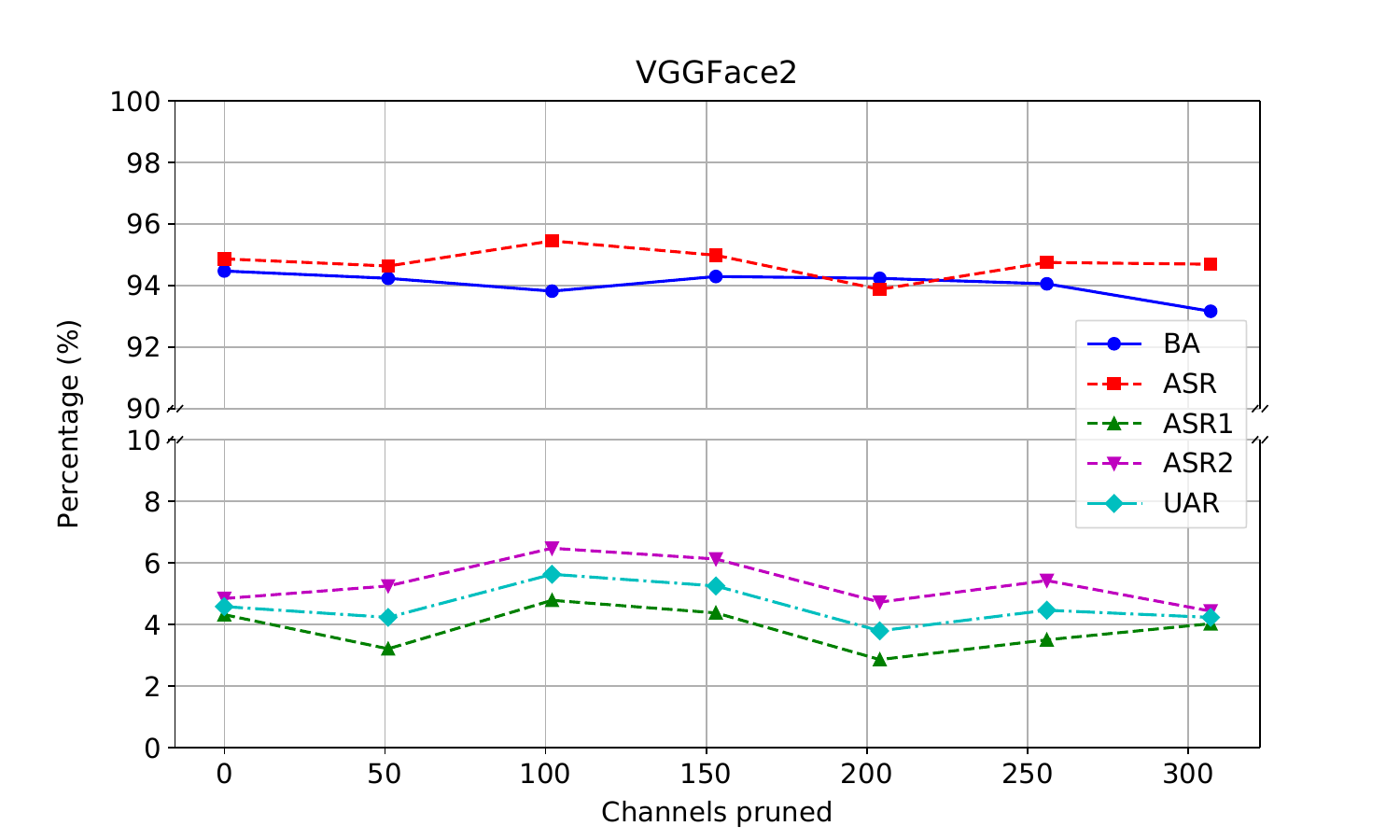}
    \caption{Results of Fine-Pruning against CCBA}
    \label{fig:7}
\end{figure}

\begin{figure}[!t]
    \centering
    \includegraphics[width=0.8\textwidth]{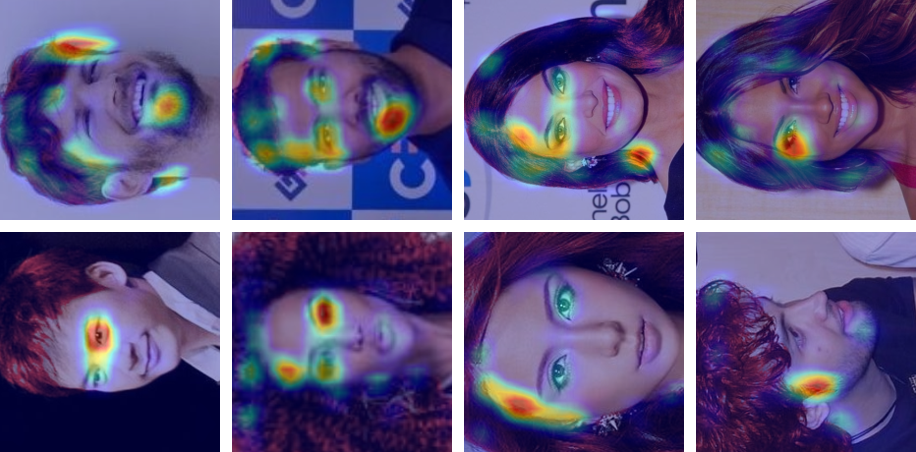}
    \caption{Grad-CAM visualization of CCBA triggered images}
    \label{fig:8}
\end{figure}

\subsubsection{Resistance to Spectral Signatures}\label{sec:5.4.2}
Spectral Signatures identifies potentially poisoned training samples by detecting anomalous directions in their feature representations. We evaluate this defense using 13,618 clean samples and 1,750 poisoned samples. As shown in Fig.~\ref{fig:5}(b), the spectral outlier score distributions of clean and poisoned samples overlap substantially, indicating that Spectral Signatures has difficulty distinguishing poisoned samples from clean samples.

\subsubsection{Resistance to Fine-Pruning}\label{sec:5.4.3}
Fine-Pruning mitigates backdoor attacks by removing channels with low activation on clean inputs and subsequently fine-tuning the model. We evaluate its effectiveness against CCBA under different pruning settings, as shown in Fig.~\ref{fig:7}. Even after pruning 307 channels and performing 10 epochs of fine-tuning, ASR remains at 94.69\%, while BA stays above 93\%. Meanwhile, $\mathrm{ASR}_1$ and $\mathrm{ASR}_2$ remain relatively low across different pruning settings. These results indicate that Fine-Pruning fails to effectively eliminate the CCBA backdoor.

\subsubsection{Grad-CAM Visualization}\label{sec:5.4.4}
Grad-CAM visualizes image regions contributing to model predictions through class activation maps. We apply Grad-CAM to the CCBA backdoored model, as shown in Fig.~\ref{fig:8}. The highlighted regions vary across different triggered images rather than consistently concentrating on a fixed location. These observations suggest that CCBA does not exhibit a consistent localized saliency pattern, making its trigger characteristics less apparent in Grad-CAM visualizations.

\begin{figure}[t]
    \centering
    \begin{minipage}[t]{0.19\linewidth}
        \centering
        \includegraphics[width=\linewidth]{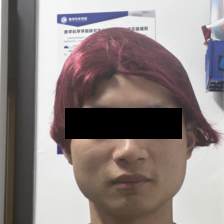}
        \par\smallskip
        {\small Identity 1}
    \end{minipage}
    \hfill
    \begin{minipage}[t]{0.19\linewidth}
        \centering
        \includegraphics[width=\linewidth]{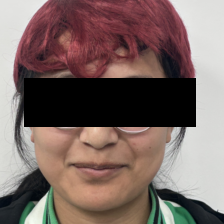}
        \par\smallskip
        {\small Identity 2}
    \end{minipage}
    \hfill
    \begin{minipage}[t]{0.19\linewidth}
        \centering
        \includegraphics[width=\linewidth]{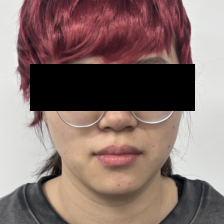}
        \par\smallskip
        {\small Identity 3}
    \end{minipage}
    \hfill
    \begin{minipage}[t]{0.19\linewidth}
        \centering
        \includegraphics[width=\linewidth]{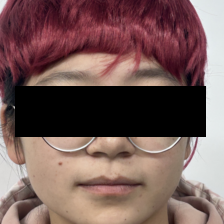}
        \par\smallskip
        {\small Identity 4}
    \end{minipage}
    \hfill
    \begin{minipage}[t]{0.19\linewidth}
        \centering
        \includegraphics[width=\linewidth]{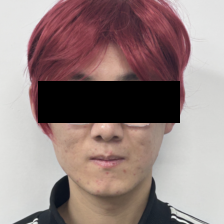}
        \par\smallskip
        {\small Identity 5}
    \end{minipage}
    \caption{Physical experiment results of CCBA across five identities}
    \label{fig:9}
\end{figure}

\subsection{Physical Experiments}\label{sec:5.5}
To explore the performance of CCBA in physical scenarios, we conduct a physical experiment using 16 facial images captured from five volunteers. The volunteers wear red wigs to simulate the hair color trigger, while image rotation serves as the second triggering condition. Fig.~\ref{fig:9} presents the facial images captured during the experiment. Under complete triggering conditions, 12 out of 16 images successfully activate the backdoor, with successful activation observed across all five identities. In contrast, only one image exhibits activation under the hair color trigger alone. These results demonstrate the potential for controllable backdoor activation on physically captured facial images. To protect privacy, the eye regions are masked in all displayed images, and all volunteers provided informed consent for participation and image publication.

\section{Conclusion and Social Impact}\label{sec:6}
In this paper, we investigated the UA problem in backdoor attacks against face recognition systems. We proposed HCBA, which employs facial semantic segmentation and localized hair color transformation to construct a semantic trigger. Building on HCBA, we further proposed CCBA by combining hair color transformation with image rotation and incorporating partially triggered samples to improve the controllability of backdoor activation. We also introduced UAR to quantify unintended backdoor activation under incomplete triggering conditions. Experimental results across different datasets and victim models demonstrate that both HCBA and CCBA achieve high attack success rates while largely preserving normal recognition performance, with CCBA exhibiting a low UAR under incomplete triggering conditions. Ablation studies provide insights into the effects of key experimental parameters, while defense and physical experiments further reveal the limitations of representative backdoor defenses against CCBA and provide evidence of its feasibility in practice.

From a social impact perspective, our research aims to reveal potential security vulnerabilities in face recognition systems and provide insights for developing more effective defense mechanisms. We hope these findings will raise awareness of backdoor threats and promote greater attention to the security of deep learning models.
\begin{credits}
\subsubsection{\ackname}
The authors thank the developers and contributors of all the projects used in this study for making their work publicly available.

\subsubsection{\discintname}
The authors have no competing interests to declare that are relevant to the content of this article.
\end{credits}

\ifdefined\pdfstartlink
  \ifnum\pdfoutput>0\relax
    \ifcsname href\endcsname\else
      \newcommand{\ManuscriptWebLink}[2]{%
        \leavevmode
        \pdfstartlink attr{/Border [0 0 0]}%
          user{/Subtype /Link /A << /S /URI /URI (\pdfescapestring{\detokenize{#1}}) >>}%
        #2\pdfendlink}
      \let\ManuscriptPrintDOI\doi
      \let\ManuscriptPrintURL\url
      \renewcommand{\doi}[1]{%
        \ManuscriptWebLink{https://doi.org/#1}{\ManuscriptPrintDOI{#1}}}
      \renewcommand{\url}[1]{%
        \ManuscriptWebLink{#1}{\ManuscriptPrintURL{#1}}}
    \fi
  \fi
\fi

\bibliographystyle{splncs04}
\bibliography{references}

\end{document}